\documentclass[11pt]{article}
\usepackage[preprint]{coling}
\usepackage{times}
\usepackage{latexsym}
\usepackage[T1]{fontenc}
\usepackage[utf8]{inputenc}
\usepackage{microtype}
\usepackage{inconsolata}
\usepackage{amsmath}
\usepackage{amssymb}
\usepackage{graphicx}
\usepackage{booktabs}
\usepackage{tikz}
\usetikzlibrary{arrows.meta,positioning,decorations.pathreplacing,calc,fit,backgrounds}

\newcommand{\sys}{\textsc{GGUFlash}}
\newcommand{\llama}{\texttt{llama.cpp}}

\newcommand{\cmark}{\checkmark}
\newcommand{\xmark}{--}

\title{\sys{}: An Inference Engine for Fast, Lossless\\Speculative Decoding of Quantized GGUF LLMs}
\author{Chi Liu\textsuperscript{1} \quad Xin Chen\textsuperscript{1} \quad Yuchuan Weng\textsuperscript{1} \quad Srinivasan Manoharan\textsuperscript{2} \\
  \textsuperscript{1}PayPal, China \qquad \textsuperscript{2}PayPal, USA \\
  \texttt{\{chiliu, xchen7, yuweng, srinivmanoharan\}@paypal.com}}

\begin{document}
\maketitle

\begin{abstract}
Quantized GGUF checkpoints are widely used to deploy open-weight large language models (LLMs), yet single-stream autoregressive decoding remains memory-bandwidth-bound by per-token weight reads. Speculative decoding amortizes this cost across candidate blocks, but on modern hybrid architectures, parallel multi-row verification can alter floating-point reductions and corrupt in-place recurrent states upon draft rejection, silently changing outputs. To address this limitation, we present \sys{}, an open-source CUDA inference engine for fast and strictly lossless speculative decoding on GGUF models. \sys{} combines load-time INT8 tensor-core weight repacking with row-invariant reductions, position-keyed sampling, and tape-and-fold recurrent state rollback across dense, Gated DeltaNet hybrid, and Mixture-of-Experts (MoE) architectures. Evaluations on NVIDIA H100 show that \sys{} outperforms plain \llama{} by $2.96$--$6.21\times$, \llama{} with native \texttt{DFlash(2)} by $1.29$--$1.88\times$, and \llama{} long-prompt prefill by $2.0$--$3.8\times$ ($2.16$--$4.40\times$ over its own plain decoder), with $100\%$ token-identical outputs. \sys{} is available on GitHub and PyPI.
\end{abstract}

\section{Introduction}
Quantized checkpoints in GGUF format are a standard way to run open-weight language models locally~\citep{gerganov2023llamacpp}. Yet interactive tasks---code synthesis, multi-step reasoning, and reproducible benchmark sweeps---remain bound by memory bandwidth, as autoregressive decoding reads the full model for every token. Even on an NVIDIA H100 (3.35\,TB/s peak bandwidth), reading a 16.6\,GB 4-bit 27B checkpoint caps single-stream decoding below 200 tokens/s (\llama{} reaches 86--88 tokens/s), and cross-request batching cannot cut single-request latency.

\begin{figure*}[t]
\centering
\resizebox{\textwidth}{!}{%
\begin{tikzpicture}[
  font=\footnotesize,
  box/.style={draw=black!65, rounded corners=2pt, align=center, inner sep=3.0pt, minimum height=9.2mm},
  pbox/.style={box, fill=blue!5},
  vbox/.style={box, fill=orange!8},
  gbox/.style={box, fill=green!9},
  tcell/.style={draw=black!65, minimum width=9.0mm, minimum height=5.4mm, inner sep=1pt, align=center, font=\footnotesize},
  acc/.style={tcell, fill=green!16},
  rej/.style={tcell, fill=red!12},
  arr/.style={-{Stealth[length=1.8mm,width=1.3mm]}, semithick, draw=black!75}
]
\node[anchor=west, font=\small\bfseries] at (0.0, 1.24) {(a) How the target checks a block of proposed tokens};

\node[pbox, text width=2.15cm] (gguf) at (1.12, 0.16) {\textbf{GGUF Weights}\\{\scriptsize Q4\_K / Q5\_K / Q6\_K}};
\node[pbox, text width=2.35cm, right=3.2mm of gguf] (repack) {\textbf{Load-Time Repack}\\{\scriptsize Planar INT8 tiles}\\[-1pt]{\scriptsize + separate scales}};
\node[vbox, text width=4.15cm, right=3.2mm of repack] (verify) {\textbf{Block Verifier}\\{\scriptsize $1{+}k$ rows share weight read;}\\[-1pt]{\scriptsize fixed-$K$ split; $(seed,pos)$ RNG}};
\node[pbox, text width=2.30cm, right=14.0mm of verify] (drafter) {\textbf{Draft Source}\\{\scriptsize Suffix lookup or}\\[-1pt]{\scriptsize \texttt{DFlash(2)} block}};
\node[gbox, text width=2.05cm, right=3.2mm of drafter] (ui) {\textbf{\texttt{gguflash}}\\{\scriptsize \texttt{run}: compare}\\[-1pt]{\scriptsize \texttt{serve}: stream}};

\draw[arr] (gguf) -- (repack);
\draw[arr] (repack) -- (verify);
\draw[arr] ([yshift=1.8mm]drafter.west) -- node[above, font=\scriptsize]{$k$ drafts} ([yshift=1.8mm]verify.east);
\draw[arr] ([yshift=-1.8mm]verify.east) -- node[below, font=\scriptsize]{hidden taps} ([yshift=-1.8mm]drafter.west);
\draw[arr] (verify.north) -- ++(0,2.5mm) -| (ui.north);

\node[anchor=west, font=\small\bfseries] at (0.0, -0.82) {(b) The target accepts two proposals and replaces the third};

\node[box, fill=gray!12, minimum width=1.48cm, minimum height=8.8mm] (st) at (0.76, -2.00) {\textbf{Committed}\\{\scriptsize $S_t, \text{KV}_{<t}$}};

\node[acc] (r0) at (2.56, -1.68) {$x_t$};
\node[acc, right=0pt of r0] (r1) {$\hat{x}_{t+1}$};
\node[acc, right=0pt of r1] (r2) {$\hat{x}_{t+2}$};
\node[rej, right=0pt of r2] (r3) {$\hat{x}_{t+3}$};
\node[font=\scriptsize, anchor=south] at ($(r0.north)!0.5!(r3.north)$) {Verify inputs (anchor + 3 drafts)};

\node[tcell, fill=green!16, below=1.4mm of r0] (o0) {$\hat{x}_{t+1}$};
\node[tcell, fill=green!16, right=0pt of o0] (o1) {$\hat{x}_{t+2}$};
\node[tcell, fill=yellow!22, right=0pt of o1] (o2) {$y_{t+3}$};
\node[tcell, fill=gray!10, right=0pt of o2] (o3) {\scriptsize unused};
\node[font=\scriptsize, anchor=north] at ($(o0.south)!0.5!(o3.south)$) {Emit $\hat{x}_{t+1}, \hat{x}_{t+2}$ + target $y_{t+3}$};

\draw[arr] (st.east) -- ([xshift=-1.0mm,yshift=-3.2mm]r0.west);

\node[vbox, text width=3.35cm] (tape) at (8.15, -2.00) {\textbf{Record All Four Rows}\\{\scriptsize Save temporary updates;}\\[-1pt]{\scriptsize leave $S_t$ unchanged}};

\node[gbox, text width=3.45cm] (fold) at (12.15, -2.00) {\textbf{Replay First Three Rows}\\{\scriptsize Apply $(x_t,\hat{x}_{t+1},\hat{x}_{t+2})$ to $S_t$;}\\[-1pt]{\scriptsize discard $\hat{x}_{t+3}$}};

\node[box, fill=blue!6, text width=1.80cm] (next) at (15.20, -2.00) {\textbf{Next Cycle}\\{\scriptsize State $S_{t+3}$}\\[-1pt]{\scriptsize Anchor $y_{t+3}$}};

\draw[arr] ([xshift=1.2mm,yshift=-3.2mm]r3.east) -- (tape.west);
\draw[arr] (tape) -- (fold);
\draw[arr] (fold) -- (next);
\end{tikzpicture}%
}
\caption{\textbf{(a)} The verifier shares weight reads across the last emitted token (the anchor) and $k$ proposals. \textbf{(b)} The upper row shows the inputs, the lower row the outputs. The verifier rejects $\hat{x}_{t+3}$ and emits $y_{t+3}$ instead. The replacement enters the saved state only when the model processes it as the next anchor.}
\label{fig:arch}
\end{figure*}
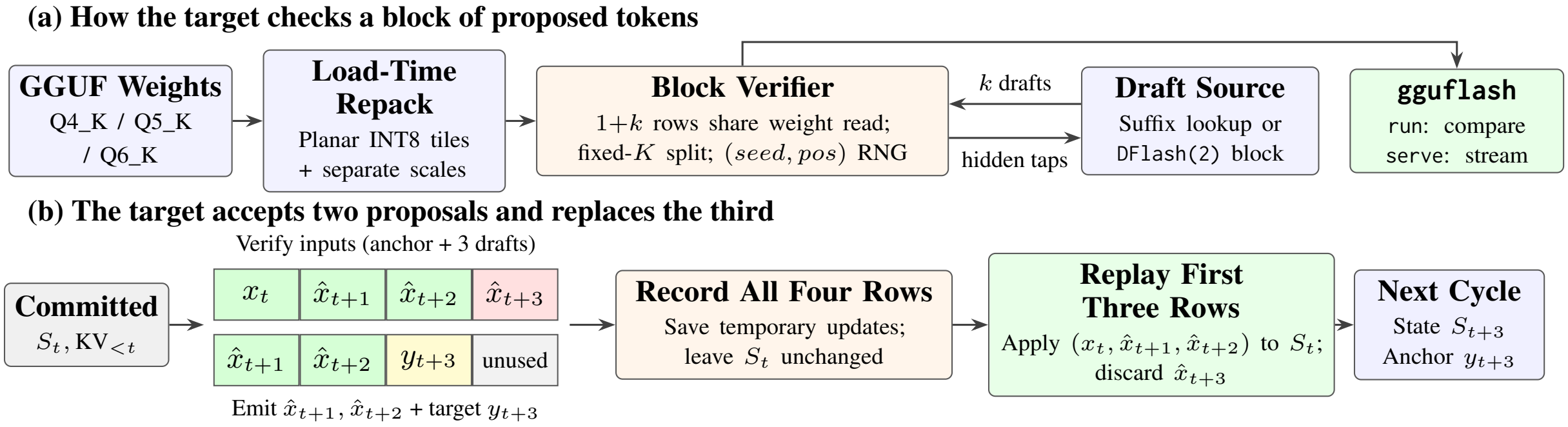

Speculative decoding breaks this ceiling by verifying a block of candidate tokens in one pass over the target weights~\citep{leviathan2023fast,chen2023accelerating}. Making block verification both fast and strictly lossless on modern GGUF models, however, faces two systems obstacles. First, varying the candidate row count on GPU tensor cores can alter floating-point reduction order or random-number consumption, flipping close token decisions and breaking reproducibility. Second, recent checkpoints pair attention with recurrent linear-attention layers such as Gated DeltaNet~\citep{yang2025gated} and sparse mixture-of-experts (MoE) routing; unlike key--value caches that rewind a pointer on rejection, recurrent layers overwrite their state in place, letting rejected drafts corrupt later tokens.

To bridge this gap, we present \sys{},\footnote{\url{https://github.com/chi2liu/gguflash}} an open-source inference engine for lossless speculative decoding on quantized GGUF models (Figure~\ref{fig:arch}). At load time, \sys{} repacks mixed GGUF quantizations into tensor-core layouts so that one weight read verifies an anchor token and $k$ proposals---from suffix lookup or \texttt{DFlash}/\texttt{DFlash~2} block drafters---inside captured execution graphs. Fixed-order reductions, deterministic expert grouping, and position-keyed sampling keep outputs invariant to block size, while a tape-and-fold mechanism adapted from Splash~\citep{incoai2026splash} commits recurrent updates only for accepted tokens.

Distributed via \texttt{pip},\footnote{\url{https://pypi.org/project/gguflash/}} \sys{} exposes a CLI runner (\texttt{gguflash run}) with built-in parity checks and an OpenAI-compatible server (\texttt{gguflash serve}) with prefix reuse and speculative lanes across dense, Gated DeltaNet hybrid, and MoE models. Across three Qwen models and three benchmarks on H100, \sys{} decodes $2.96$--$6.21\times$ faster than plain \llama{} and $1.29$--$1.88\times$ faster than \llama{}+\texttt{DFlash(2)} ($2.16$--$4.40\times$ over its own plain decoder), prefills long prompts $2.0$--$3.8\times$ faster, and matches plain decoding token-for-token in all 5,400 greedy and stochastic runs on H100, A100, and RTX PRO 6000.

\section{Related Work}
\label{sec:related}

\begin{table}[t]
\centering\scriptsize
\setlength{\tabcolsep}{3.0pt}
\begin{tabular}{@{}lcccc@{}}
\toprule
Capability & \llama{}\textsuperscript{a} & vLLM/SGL\textsuperscript{b} & Splash & \sys{} \\
\midrule
Accelerator & CPU/GPU & CUDA & Metal & CUDA \\
Hybrid+MoE GGUF & \cmark & \xmark\textsuperscript{b} & \cmark & \cmark \\
\texttt{DFlash(2)} draft & \cmark & \xmark & \cmark & \cmark \\
CLI parity check & \xmark & \xmark & \xmark & \cmark \\
Speculative lanes & \xmark & \xmark & \xmark & \cmark \\
\bottomrule
\end{tabular}
\caption{GGUF support in the builds we tested. A dash means the feature was unavailable in that build. \textsuperscript{a}\llama{} \texttt{f5100a8}. \textsuperscript{b}vLLM 0.11.0 and SGLang 0.5.21.}
\label{tab:compare}
\end{table}

\paragraph{GGUF runtimes and NLP system toolkits.}
\llama{}~\citep{gerganov2023llamacpp} already supports prompt lookup and native \texttt{DFlash(2)} speculation. Of our three GGUF checkpoints, the vLLM~\citep{kwon2023efficient} and SGLang builds we tested loaded only the dense 8B model (Table~\ref{tab:compare}). Xinference~\citep{lu-etal-2024-xinference} manages multiple serving backends, while ArcLight~\citep{xu-etal-2026-arclight} reduces memory traffic on many-core CPUs. Our interface follows the example of PyMarian~\citep{gowda-etal-2024-pymarian} and Evalica~\citep{ustalov-2025-evalica} in exposing an optimized backend through a small set of commands. We include an output comparison in the timing command itself.

\paragraph{Speculative decoding and low-bit verification.}
Drafts can come from auxiliary heads~\citep{cai2024medusa} or target features~\citep{li2024eagle}, and verifiers can check entire token trees~\citep{miao2024specinfer}. We check a single sequence, using suffix lookup~\citep{saxena2023pld} or the released \texttt{DFlash}~\citep{chen2026dflash,zlab2025dflash8b} and \texttt{DFlash~2}~\citep{incoai2026dflash2,incoai2026draft} drafters. Our closest predecessor, Splash~\citep{incoai2026splash}, combines GGUF, \texttt{DFlash~2} and recurrent rollback on Apple Metal. On tensor-core GPUs, sharing low-bit weights across rows~\citep{frantar2024marlin} raises a numerical problem: a row must give the same result alone and in a block.

\section{System Architecture}
\label{sec:system}
As shown in Figure~\ref{fig:arch}a, \sys{} couples a C++/CUDA backend---comprising a load-time GGUF repacker, a graph-captured block verifier, a hybrid KV/recurrent state manager, and pluggable drafters---with Python CLI and HTTP frontends across the three model families in Table~\ref{tab:scope}. With checkpoint, GPU, prefill path, KV precision, and seed fixed, \sys{} guarantees \emph{lossless} decoding: every emitted token ID matches plain generation. Below we detail the anchor-delayed cycle (\S\ref{sec:invariant}), row-invariant verification (\S\ref{sec:gemv}), and recurrent rollback with position-keyed sampling (\S\ref{sec:tape}).

\subsection{Speculative Cycle and Anchor-Delayed State}
\label{sec:invariant}
\sys{} maintains a one-token lag between emitted output and committed model state: at the start of each cycle, the user has already received token $x_t$---the \emph{anchor}---which the target model has not yet ingested. To propose $k$ continuations, the drafter first searches the context for a matching suffix~\citep{saxena2023pld}; on a miss, a neural block drafter (\texttt{DFlash}/\texttt{DFlash~2}) predicts $\hat{x}_{t+1:t+k}$ in one pass from tapped target hidden states. The target verifier then evaluates $(x_t, \hat{x}_{t+1}, \dots, \hat{x}_{t+k})$ together under a causal mask.

Figure~\ref{fig:arch}b traces a partial match where the target agrees with $\hat{x}_{t+1}$ and $\hat{x}_{t+2}$ but rejects $\hat{x}_{t+3}$ in favor of $y_{t+3}$. The engine emits $\hat{x}_{t+1}, \hat{x}_{t+2}, y_{t+3}$, commits state across the three valid inputs $(x_t, \hat{x}_{t+1}, \hat{x}_{t+2})$, and promotes $y_{t+3}$ to the next anchor. In general, accepting a prefix of length $a \in [0, k]$ commits $a{+}1$ inputs and emits $a{+}1$ tokens, guaranteeing forward progress even when $a{=}0$.

\subsection{Row-Invariant Tensor-Core Verification}
\label{sec:gemv}
A single GGUF file often mixes multiple block formats (\texttt{Q4\_K}, \texttt{Q5\_K}, \texttt{Q6\_K}, \texttt{Q8\_0}, \texttt{IQ4\_XS}). Rather than dequantizing per step, \sys{} repacks weights once at load time into 16-byte lane-aligned tiles matching the INT8 tensor-core instruction (\texttt{mma.m16n8k32}), storing scales and minima in separate arrays while quantizing activations on the fly. Verifying 8 or 16 rows therefore reads each dense weight matrix once inside per-bucket execution graphs.

To prevent block size from perturbing rounding, dot products partition strictly along inner dimension $K$ and reduce across warps in fixed order, yielding bit-identical projections from 1 to 64 rows on 27B; Flash-Decoding attention likewise merges split-$K$ chunks in fixed serial order~\citep{dao2022flashattention}. For the 35B MoE model (one shared plus eight of 256 routed experts per token), the router breaks score ties by lower expert index, groups active rows by expert on device to coalesce weight reads, and accumulates expert outputs in fixed slot order.

\begin{table}[t]
\centering\scriptsize
\setlength{\tabcolsep}{2.8pt}
\begin{tabular}{@{}llrrr@{}}
\toprule
Model (Quant.) & Arch. & GGUF & $k$ & VRAM (P/S) \\
\midrule
\texttt{Qwen3-8B} (\texttt{Q4\_K\_M}) & Dense & 5.0\,GB & 15 & 6.3/8.3\,GiB \\
\texttt{Qwen3.8-27B} (\texttt{UD-Q4}) & GDN Hyb. & 16.6\,GB & 7 & 21.9/25.3\,GiB \\
\texttt{Qwen3.6-35B-A3B} (\texttt{UD-Q4}) & GDN+MoE & 22.1\,GB & 7 & 22.0/22.8\,GiB \\
\bottomrule
\end{tabular}
\caption{Supported GGUF checkpoints (\texttt{UD-Q4} = \texttt{UD-Q4\_K\_M}), max draft block $k$, and peak H100 VRAM (plain/speculative) at 2,048 context including prefill buffers.}
\label{tab:scope}
\end{table}

\subsection{Tape-and-Fold Rollback and Sampling}
\label{sec:tape}
When $\hat{x}_{t+3}$ is rejected in Figure~\ref{fig:arch}b, attention layers simply rewind their valid KV length, whereas each Gated DeltaNet (GDN) head mutates a $128{\times}128$ recurrent state and short causal-convolution history in place. To avoid snapshotting full state matrices per candidate, verification leaves the committed state $S_t$ untouched and logs per-row convolution inputs and recurrent deltas to a scratch \emph{tape}; once $a$ is known, a second kernel (\texttt{fold}) replays only the anchor and $a$ accepted rows into $S_{t+a+1}$.

On long prompts, compiler FMA contraction initially caused slight drift between verification and replay; enforcing explicit round-to-nearest intrinsics (\texttt{\_\_fmaf\_rn}, \texttt{\_\_fmul\_rn}) in both kernels eliminated this discrepancy. Finally, stochastic verification derives each random draw directly from \texttt{(seed, position)} rather than a stateful counter, so rejected proposals never shift downstream sampling draws.

\section{System Usage and Demonstration}
\label{sec:demo}
Released under the Apache-2.0 license for NLP researchers and local-LLM developers, \sys{} ships prebuilt CUDA~12 and~13 binaries in a \texttt{pip} wheel for Linux x86-64 (\texttt{sm\_80+} GPUs) with no local compilation. Running \texttt{gguflash check} verifies the GPU, driver, and cuBLAS environment; on first use, \sys{} automatically resolves and caches the GGUF checkpoint and matching \texttt{DFlash(2)} draft from Hugging Face (or loads local files offline), starting at 8.3\,GiB VRAM for \texttt{Qwen3-8B} at 2,048 context (Table~\ref{tab:scope}; setup in Appendix~\ref{app:repro}). An accompanying 99-second screencast demonstrates both live workflows below.

\begin{figure}[t]
\centering
\begin{tikzpicture}[font=\scriptsize]
\node[draw=black!35, rounded corners=3pt, fill=gray!4, inner sep=0pt, text width=0.985\columnwidth] (card) {%
  \begin{minipage}{\linewidth}
  \colorbox{black!82}{\parbox{\dimexpr\linewidth-2\fboxsep\relax}{\color{white}\scriptsize\ttfamily\textbf{\ \ gguflash run} --- H100 (Qwen3.8-27B, temp=0.7, seed=5)}}\\[-1pt]
  \hspace*{3pt}\begin{minipage}{\dimexpr\linewidth-6pt\relax}
  \vspace{2.5pt}
  {\scriptsize\textbf{Prompt:} \emph{Write a concise Python function that merges two sorted lists. Code only, no comments or docstrings.}}\\[2pt]
  {\ttfamily\scriptsize def merge\_sorted(a, b):\\
  \ \ \ \ i = j = 0; res = []; ...}\\[2.5pt]
  \colorbox{green!13}{\parbox{\dimexpr\linewidth-2\fboxsep\relax}{\ttfamily\scriptsize\textbf{plain:} 109.3 $\to$ \textbf{spec:} 325.8 tok/s (\textbf{2.98$\times$}, 3.94 tok/cyc)\\
  \textbf{outputs identical (93 tokens): YES}}}\\[2.5pt]
  {\color{black!35}\hrule height 0.4pt}
  \vspace{2pt}
  {\scriptsize\textbf{Try the smaller 8B model locally:}}\\[1pt]
  {\ttfamily\scriptsize \$ MODEL=unsloth/Qwen3-8B-GGUF:Q4\_K\_M\\
  \$ gguflash run -{}-model "\$MODEL" -{}-ctx 2048 -n 96 \textbackslash\\
  \ \ \ -{}-prompt "..."\\
  \$ gguflash serve -{}-model "\$MODEL" -{}-ctx auto -{}-lanes auto}
  \vspace{2.5pt}
  \end{minipage}
  \end{minipage}%
};
\end{tikzpicture}
\caption{A sampled 27B run on H100 (top) and commands for the smaller 8B model (bottom). Appendix~\ref{app:repro} gives the exact replay commands.}
\label{fig:demo}
\end{figure}

\begin{figure*}[t]
\centering
\includegraphics[width=\textwidth]{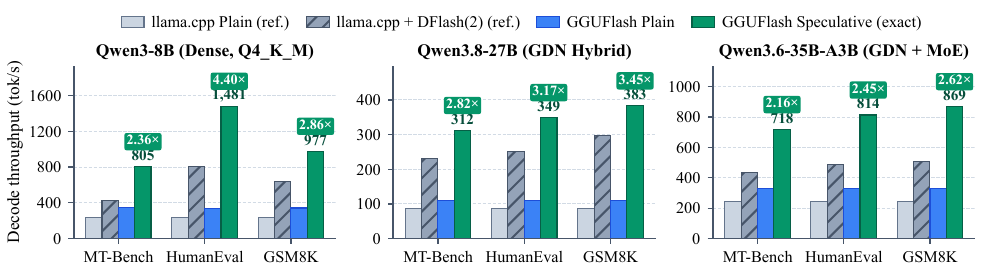}
\caption{H100 decode throughput across both engines. Gray bars show \llama{} plain and \llama{}+\texttt{DFlash(2)}; colored bars show \sys{}. Labels above the bars give the paired speedup within \sys{} (\textbf{vs.\ Plain} in Table~\ref{tab:main}); the panels use different vertical scales.}
\label{fig:speedup}
\end{figure*}

\paragraph{Side-by-side CLI parity and profiling (\texttt{gguflash run}).}
Given any prompt, a CPU-only \texttt{llama-server} sidecar applies the chat template once and passes identical input token IDs to the plain and speculative decoders back-to-back. As shown in Figure~\ref{fig:demo}, the terminal reports decode throughput (\texttt{tok/s}), accepted block yield (\texttt{tok/cyc}), and an exact token-ID check (\texttt{outputs identical (93 tokens): YES}); on this sampled 27B run, emitting 3.94 tokens per cycle delivers a $2.98\times$ wall-clock speedup ($325.8$ vs.\ $109.3$ tokens/s) after draft and multi-row verification overhead. Any token mismatch triggers a nonzero exit code for automated CI regression testing. Varying \texttt{-{}-seed} or switching from code synthesis to open-ended prose lets users directly inspect how output predictability governs acceptance yield while confirming parity at each seed.

\paragraph{OpenAI-compatible streaming and stateful serving (\texttt{gguflash serve}).}
For application integration, \texttt{gguflash serve} exposes \texttt{/v1/chat/completions} and \texttt{/v1/completions} to standard OpenAI SDKs and chat UIs, supporting token streaming (333.1 vs.\ 334.3 tokens/s on 27B), \texttt{reasoning\_content}, incremental \texttt{tool\_calls}, multimodal \texttt{-{}-mmproj} inputs on the hybrid models, and concurrent speculative \texttt{-{}-lanes}. Across multi-turn sessions, the prefix cache snapshots both attention KV caches and GDN recurrent states: in a 5,538-token 35B-A3B follow-up turn, reusing 5,537 cached tokens cuts prefill from 510 to 4\,ms with identical output.

\begin{table*}[t]
\centering\footnotesize
\setlength{\tabcolsep}{3.5pt}
\begin{tabular}{@{}llrrrrrrrr@{}}
\toprule
& & \multicolumn{2}{c}{\llama{} (H100)} & \multicolumn{2}{c}{\sys{} (H100)} & \multicolumn{3}{c}{Speculative speedup ratios} & \\
\cmidrule(lr){3-4}\cmidrule(lr){5-6}\cmidrule(lr){7-9}
Model & Dataset & Plain & +DFlash(2) & Plain & Speculative & vs.\ Plain & vs.\ ll. & vs.\ ll.+DF & Tok./cyc. \\
\midrule
\texttt{Qwen3-8B} & MT-Bench & 238.0 & 429 & $343.1 \pm 7.7$ & $805 \pm 391$ & $2.36\times$ & $3.38\times$ & $1.88\times$ & 4.2 \\
(Dense, Q4\_K\_M) & HumanEval & 238.5 & 802 & $337.2 \pm 5.3$ & $1481 \pm 276$ & $4.40\times$ & $6.21\times$ & $1.85\times$ & 7.8 \\
 & GSM8K & 239.4 & 640 & $342.1 \pm 2.0$ & $977 \pm 136$ & $2.86\times$ & $4.08\times$ & $1.53\times$ & 5.1 \\
\midrule
\texttt{Qwen3.8-27B} & MT-Bench & 87.9 & 230 & $110.9 \pm 0.5$ & $312 \pm 82$ & $2.82\times$ & $3.56\times$ & $1.36\times$ & 3.7 \\
(GDN Hybrid) & HumanEval & 87.8 & 250 & $110.4 \pm 0.4$ & $349 \pm 53$ & $3.17\times$ & $3.98\times$ & $1.40\times$ & 4.1 \\
 & GSM8K & 86.2 & 296 & $110.9 \pm 0.2$ & $383 \pm 65$ & $3.45\times$ & $4.44\times$ & $1.29\times$ & 4.5 \\
\midrule
\texttt{Qwen3.6-35B-A3B} & MT-Bench & 242.9 & 434 & $331.8 \pm 1.5$ & $718 \pm 171$ & $2.16\times$ & $2.96\times$ & $1.65\times$ & 4.6 \\
(GDN + MoE) & HumanEval & 242.7 & 487 & $332.2 \pm 1.4$ & $814 \pm 102$ & $2.45\times$ & $3.36\times$ & $1.67\times$ & 5.3 \\
 & GSM8K & 242.4 & 506 & $331.2 \pm 2.1$ & $869 \pm 94$ & $2.62\times$ & $3.58\times$ & $1.72\times$ & 5.6 \\
\bottomrule
\end{tabular}
\caption{H100 greedy decode throughput in tokens/s, excluding prefill. \textbf{vs.\ Plain} is the mean per-prompt speedup over \sys{} plain decoding; \textbf{vs.\ ll.} and \textbf{vs.\ ll.+DF} divide \sys{} mean speculative throughput by \llama{} plain and \llama{}+\texttt{DFlash(2)}. Each row covers 80 prompts: three runs per prompt for \sys{} (mean $\pm$ SD) and plain \llama{}, one for \llama{} with a BF16 draft.}
\label{tab:main}
\end{table*}

\begin{figure*}[t]
\centering
\includegraphics[width=\textwidth]{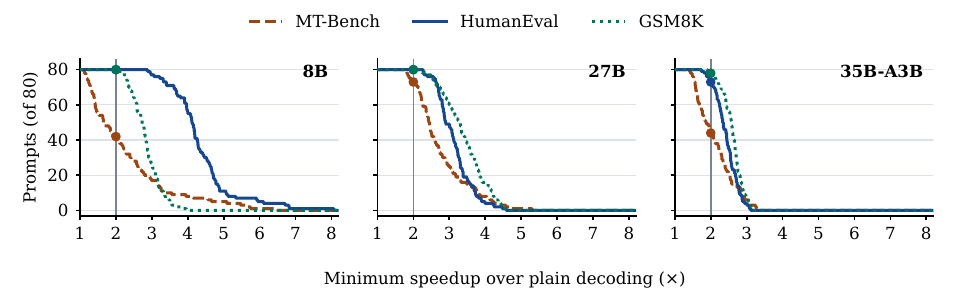}
\caption{Per-prompt speedup tail distribution on H100. Each curve counts unique prompts (out of 80) whose mean paired speedup meets or exceeds the horizontal threshold; the dashed line marks $2\times$.}
\label{fig:gains}
\end{figure*}

\section{Experimental Evaluation}
\label{sec:eval}
\subsection{Experimental Setup}
We benchmark \sys{} against \llama{} (\texttt{f5100a8}, \texttt{-fa on -ngl 99}) in plain and native \texttt{DFlash(2)} modes with identical drafts on an H100 80\,GB GPU (CUDA~13.0). Across the models in Table~\ref{tab:scope}, we run 80 prompts each from MT-Bench~\citep{zheng2023mtbench}, HumanEval~\citep{chen2021humaneval}, and GSM8K~\citep{cobbe2021gsm8k}, applying the chat template once (thinking off on 8B, on for hybrids). At context 2,048, \texttt{gguflash -{}-list} greedily generates 256 tokens, checks all 256 IDs, and times the 255 post-prefill tokens over three runs per prompt, reporting mean paired speedups and ratios over both \llama{} baselines.

\subsection{Decoding Throughput}
\sys{} leads \llama{} in both modes across all nine cells (Figure~\ref{fig:speedup}, Table~\ref{tab:main}). Load-time INT8 repacking and graph capture make plain \sys{} $1.26$--$1.44\times$ faster than plain \llama{} ($1.05$--$1.32\times$ up to $B{=}16$; Table~\ref{tab:batch}). With speculation, \sys{} reaches $2.96$--$6.21\times$ plain \llama{}---peaking at 1,481, 383, and 869 tokens/s on 8B, 27B, and 35B-A3B---and $1.29$--$1.88\times$ \llama{}+\texttt{DFlash(2)} ($1.44$--$1.80\times$ on full-256-token non-EOS server runs; Appendix~\ref{app:audit}), while adding $2.16$--$4.40\times$ over plain \sys{}.

\subsection{Exactness and Task Quality}
All 5,040 greedy pairs (2,160 H100, 720 A100, 2,160 RTX PRO 6000) matched on $100\%$ of tokens. On H100 ($\text{temp.}{=}0.7$, $\text{top-}p{=}0.95$), 30 prompts per model across seeds $\{3, 5, 7, 11\}$ yielded four distinct continuations per prompt while matching on all 256 IDs across all 360 pairs (Appendix~\ref{app:audit}); explicit round-to-nearest replay (\S\ref{sec:tape}) likewise preserved parity on 30K-token 27B inputs. With thinking disabled (Table~\ref{tab:acc}), both \sys{} modes solve the exact same GSM8K and HumanEval counts, matching \llama{}.

\begin{table}[t]
\centering\scriptsize
\setlength{\tabcolsep}{2.2pt}
\begin{tabular}{@{}llrrr@{}}
\toprule
& & & \multicolumn{2}{c}{\sys{}} \\
\cmidrule(l){4-5}
Benchmark ($N$) & Model & \llama{} & Plain & Spec. \\
\midrule
GSM8K (1,319) & 8B & 1,232 (93.4\%) & 1,236 (93.7\%) & 1,236 (93.7\%) \\
GSM8K (400) & 27B & 358 (89.5\%) & 356 (89.0\%) & 356 (89.0\%) \\
GSM8K (400) & 35B-A3B & 365 (91.2\%) & 371 (92.8\%) & 371 (92.8\%) \\
\midrule
HumanEval (164) & 8B & 139 (84.8\%) & 139 (84.8\%) & 139 (84.8\%) \\
HumanEval (164) & 27B & 153 (93.3\%) & 152 (92.7\%) & 152 (92.7\%) \\
HumanEval (164) & 35B-A3B & 153 (93.3\%) & 152 (92.7\%) & 152 (92.7\%) \\
\bottomrule
\end{tabular}
\caption{Problems solved with greedy decoding and thinking disabled. We allow 640 tokens on GSM8K and 768 on HumanEval (sandboxed \texttt{pass@1}).}
\label{tab:acc}
\end{table}

\begin{figure*}[t]
\centering
\includegraphics[width=\textwidth]{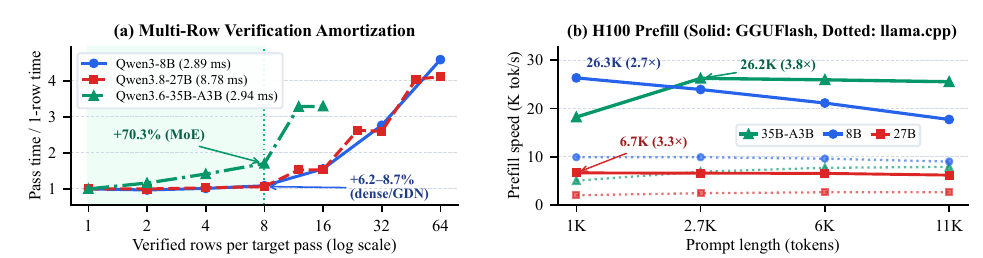}
\caption{H100 scaling: \textbf{(a)} multi-row verification time normalized to one row at context 2,048 (1-row times in legend); \textbf{(b)} prefill throughput on identical inputs (best of three runs; Table~\ref{tab:prefill}), with cross-engine speedups over \llama{}.}
\label{fig:analysis}
\end{figure*}

\section{Performance Analysis}
\label{sec:analysis}

\subsection{Acceptance and Drafter Ablation}
Speedup tracks output predictability: on 8B, each cycle emits $7.8$ tokens on \texttt{HumanEval} versus $4.2$ on \texttt{MT-Bench}, for paired mean speedups of $4.40\times$ ($[4.22,4.61]$) and $2.36\times$ ($[2.11,2.63]$). Because slower prompts dominate elapsed time, all 240 chat runs drop from $178.49$ to $91.45$\,s---a $1.95\times$ total speedup (Table~\ref{tab:audit}). At $2\times$ in Figure~\ref{fig:gains}, 73/80 chat prompts qualify on 27B versus 42 on 8B and 44 on 35B-A3B, though 8B retains higher chat throughput ($805$ vs.\ $312$~tokens/s). On 20 \texttt{HumanEval} prompts (Table~\ref{tab:abl}), suffix lookup lifts 8B from $325.5$ to $557.1$~tokens/s, neural \texttt{DFlash} reaches $1{,}301.5$, and both together reach $1{,}396.7$, with a similar margin on 27B.

\subsection{Verification, Prefill, and Concurrency}
Dense layers share weight tiles across candidate rows, so eight-row verification adds only $8.7\%$ latency over one row on 8B and $6.2\%$ on 27B (Figure~\ref{fig:analysis}a). In \texttt{Qwen3.6-35B-A3B}, each row routes to eight of 256 experts, widening HBM weight reads; device-side expert grouping cuts the eight-row pass from $5.9$ to $5.1$\,ms ($+70.3\%$ over one row). Before decoding, Hopper \texttt{wgmma} projections and chunked WY GDN prefill run 1K--11K prompts at $2.0$--$3.8\times$ \llama{}, hitting $26.2$K~tokens/s on 35B-A3B at 2,699 tokens (Figure~\ref{fig:analysis}b; Table~\ref{tab:prefill}). Under concurrent 27B H100 load, multi-lane speculation beats plain batching at four streams ($459$--$557$ vs.\ $421$~tokens/s; plain batching leads \texttt{llama-batched-bench} by $1.17$--$1.32\times$, Table~\ref{tab:batch}), while plain batching wins at six ($612$ vs.\ $476$--$596$) as target verification batches across lanes whereas drafting stays sequential.

\subsection{Cross-GPU Portability}
Tokens per cycle shift by at most ${\sim}0.1$ across GPUs, whereas throughput ratios reflect kernel tuning (Table~\ref{tab:portability}; Appendix~\ref{app:hardware}): \sys{} leads \llama{}+\texttt{DFlash(2)} by $1.26$--$2.04\times$ on A100 (\texttt{sm\_80}), and on untuned RTX PRO 6000 Blackwell (\texttt{sm\_120}) retains $1.25$--$1.57\times$ on 8B and $1.33$--$1.34\times$ on 35B-A3B while matching on 27B ($1.00$--$1.07\times$; $2.8$--$3.5\times$ plain \llama{}).

\begin{table}[t]
\centering\scriptsize
\setlength{\tabcolsep}{1.8pt}
\begin{tabular}{@{}llccc@{}}
\toprule
GPU (Arch.) & Ref.\ vs.\ \llama{} & 8B & 27B & 35B-A3B \\
\midrule
H100 80\,GB & Plain / ll.\ plain & 1.41--1.44$\times$ & 1.26--1.29$\times$ & 1.37$\times$ \\
(\texttt{sm\_90}) & Spec./ll.+DF(2) & 1.53--1.88$\times$ & 1.29--1.40$\times$ & 1.65--1.72$\times$ \\
\midrule
A100 80\,GB & Plain / ll.\ plain & 1.37--1.38$\times$ & 1.21--1.23$\times$ & 1.36--1.38$\times$ \\
(\texttt{sm\_80}) & Spec./ll.+DF(2) & 1.63--2.04$\times$ & 1.26--1.34$\times$ & 1.81--1.86$\times$ \\
\midrule
RTX PRO 6000 & Plain / ll.\ plain & 1.10--1.11$\times$ & 1.03$\times$ & 1.02--1.03$\times$ \\
(\texttt{sm\_120}) & Spec./ll.+DF(2) & 1.25--1.57$\times$ & 1.00--1.07$\times$ & 1.33--1.34$\times$ \\
\bottomrule
\end{tabular}
\caption{Same-GPU throughput ratios of \sys{} over \llama{} across three tasks (plain and \texttt{DFlash(2)}).}
\label{tab:portability}
\end{table}

\section{Conclusion}
\label{sec:conclusion}
We presented \sys{}, an open-source inference engine for lossless block-speculative GGUF decoding without checkpoint conversion. Coupling architecture-aware quantized kernels with suffix and \texttt{DFlash} block drafting under deterministic verification accelerates both prefill and generation over \llama{} across dense (\texttt{Qwen3-8B}), recurrent-hybrid (\texttt{Qwen3.8-27B}), and MoE (\texttt{Qwen3.6-35B-A3B}) models---up to $6.21\times$ over plain \llama{} and $1.88\times$ over \llama{}+\texttt{DFlash(2)} on H100 with exact parity across 5,400 greedy and sampled runs. Released under Apache-2.0 with prebuilt \texttt{pip} wheels, a parity-auditing CLI, and an OpenAI-compatible server, \sys{} works out of the box; future work will batch drafting across concurrent lanes, add Blackwell (\texttt{sm\_120}) schedules, and broaden model support.

\section*{Limitations}
\label{sec:limitations}
\sys{} currently targets single-GPU execution across three Qwen families (Table~\ref{tab:scope}), requiring a compatible \texttt{DFlash} draft and extra VRAM for draft buffers and long-context KV caches; multi-GPU parallelism and non-Qwen backbones are not yet supported. Sequential neural drafting causes plain batching to overtake speculation above four concurrent 27B streams, and current kernels target Ampere/Hopper rather than Blackwell (\texttt{sm\_120}). Decode speedups exclude model loading and network I/O, and sampling parity holds under fixed KV precision, prefill chunking, and \sys{}'s 64-candidate top-$p$ prefilter.

\section*{Ethics Statement}
Lossless speculation preserves the target model's output distribution, neither amplifying nor mitigating upstream biases or safety risks; users must follow each checkpoint's license and usage terms, and all evaluated artifacts are public. By default, \texttt{gguflash serve} binds to \texttt{127.0.0.1} without authentication, retains prefix caches, fetches missing weights unless offline, and accepts image URLs; shared or network-exposed deployments require authentication, cache isolation, and URL filtering.

\clearpage
\bibliography{custom}

\clearpage
\appendix
\section{Experimental Setup, Checkpoints, and Reproduction}
\label{app:repro}

\subsection{Environment and Usage Examples}
\sys{} targets Linux x86-64 (\texttt{manylinux\_2\_31}) with Python~$\ge 3.9$ and an NVIDIA GPU of compute capability~$8.0$ or higher. Each release wheel bundles both CUDA~12 (driver~$\ge 525$) and CUDA~13 (driver~$\ge 580$, with \texttt{gguflash[cu13]} supplying cuBLAS for native Blackwell execution). The first invocation caches the target GGUF and companion draft from Hugging Face; subsequent or air-gapped runs operate offline via \texttt{HF\_HUB\_OFFLINE=1} or local checkpoint paths. Interactive CLI calls handle tokenization automatically, whereas the benchmark harnesses in \path{dev/benchmarks/} pass pre-tokenized prompt lists directly to the native binary via \texttt{-{}-list}.

{\footnotesize
\begin{verbatim}
pip install gguflash==0.1.1
gguflash check
MODEL=unsloth/Qwen3-8B-GGUF:Q4_K_M
gguflash run --ctx 2048 -n 96 --model "$MODEL" \
  --prompt "Explain why the sky is blue in \
two sentences."
gguflash serve --ctx 2048 --model "$MODEL"
\end{verbatim}
}

\noindent Once \texttt{gguflash serve} is listening, standard OpenAI clients or \texttt{curl} can stream completions:
{\footnotesize
\begin{verbatim}
API=http://127.0.0.1:8000/v1
curl -N "$API/chat/completions" \
  -H 'Content-Type: application/json' \
  -d '{"model":"unsloth/Qwen3-8B-GGUF:Q4_K_M",
       "messages":[{"role":"user",
       "content":"Why is the sky blue?"}],
       "max_tokens":96,"stream":true}'
\end{verbatim}
}

\noindent The command below reproduces the sampled 27B run shown in Figure~\ref{fig:demo}. In the companion 8B greedy screen recording (4,096 context, 96-token budget), plain and speculative modes match across all 57 generated tokens while throughput rises from $353.4$ to $451.8$~tokens/s ($1.28\times$, $2.29$~tokens/cycle):
{\footnotesize
\begin{verbatim}
MODEL=unsloth/Qwen3.8-27B-GGUF:UD-Q4_K_M
PROMPT="Write a concise Python function that"
PROMPT="$PROMPT merges two sorted lists."
PROMPT="$PROMPT Code only, no comments or"
PROMPT="$PROMPT docstrings."
gguflash run --model "$MODEL" --ctx 4096 -n 256 \
  --temp 0.7 --top-p 0.95 --seed 5 \
  --prompt "$PROMPT"
\end{verbatim}
}

\subsection{Pinned Checkpoints and Licenses}
\sys{} is released under the Apache-2.0 license. Our evaluation pins three Unsloth GGUF target snapshots---\href{https://huggingface.co/unsloth/Qwen3-8B-GGUF/tree/a6adef130ffb23ddaf1a62fec9dced968c9bc482}{\texttt{Qwen3-8B}} (\texttt{Q4\_K\_M})~\citep{yang2025qwen3}, \href{https://huggingface.co/unsloth/Qwen3.8-27B-GGUF/tree/4af51b3542f775b0a8e4b310bfb3f17e01c306c9}{\texttt{Qwen3.8-27B}} (\texttt{UD-Q4\_K\_M}), and \href{https://huggingface.co/unsloth/Qwen3.6-35B-A3B-GGUF/tree/a483e9e6cbd595906af30beda3187c2663a1118c}{\texttt{Qwen3.6-35B-A3B}} (\texttt{UD-Q4\_K\_M})---paired with the \href{https://huggingface.co/z-lab/Qwen3-8B-DFlash-b16/tree/9b41424b7109f9c5413454f481b09a82b85333f4}{\texttt{8B DFlash}}, \href{https://huggingface.co/incoai/Qwen3.8-27B-DFlash2/tree/015e795645c74b1a0eeef3b570031fb62e769bc5}{\texttt{27B DFlash~2}}, and \href{https://huggingface.co/incoai/Qwen3.6-35B-A3B-DFlash2/tree/51ef7b6923ad6c14cb1bb41c37a9041446496ab6}{\texttt{35B-A3B DFlash~2}} draft checkpoints (all Apache-2.0). Both recurrent-hybrid models are evaluated with the learned block-length selector disabled. Prompt-construction scripts and parity regression suites reside in \path{dev/benchmarks/} and \path{docs/validate.md} of the repository.

\subsection{Baseline Configuration for \texttt{llama.cpp}}
We compile \llama{} at commit \texttt{f5100a8} with CUDA enabled and convert each Hugging Face draft directory to BF16 GGUF via \href{https://github.com/ggml-org/llama.cpp/blob/f5100a8/convert_hf_to_gguf.py}{\texttt{convert\_hf\_to\_gguf.py}} (\texttt{-{}-outtype bf16 -{}-target-model-dir <TARGET\_HF>}). Each configuration runs on a dedicated GPU via \texttt{llama-server}:
{\footnotesize
\begin{verbatim}
llama-server -m "$TARGET_GGUF" -md "$DRAFT_GGUF" \
  -ngl 99 -fa on --parallel 1 -c 4096 \
  --spec-type draft-dflash2 --spec-draft-n-max 7
\end{verbatim}
}
\noindent For \texttt{Qwen3-8B}, we set \texttt{-{}-spec-type draft-dflash} and \texttt{-{}-spec-draft-n-max 15}; plain baselines omit \texttt{-md} and the \texttt{-{}-spec-*} flags. Benchmark requests specify \texttt{n\_predict=256}, \texttt{temperature=0}, \texttt{top\_k=1}, and \texttt{cache\_prompt=false}.

\section{Per-Prompt Throughput Distribution}
\label{app:stats}
Table~\ref{tab:stats} reports per-prompt summary statistics on H100. Each prompt's rate first averages three repeated runs; 95\% confidence intervals use a 10,000-resample prompt-level bootstrap. Speedup denotes the paired plain-to-speculative throughput ratio within \sys{}, and $\tau$ gives the min--max range of tokens emitted per verification cycle (including the guaranteed anchor token). Figure~\ref{fig:gains} plots, for each threshold~$s$, the number of prompts out of 80 whose three-run speculative throughput sum divided by three-run plain throughput sum in \path{h100-gguflash-release-pairs.csv} is at least~$s$ (e.g., 42 on \texttt{MT-Bench} and 80 each on \texttt{HumanEval} and \texttt{GSM8K} for 8B at $s{=}2$).

\begin{table*}[tbp]
\centering\small
\setlength{\tabcolsep}{2.6pt}
\begin{tabular}{llrrrrrrr}
\toprule
Model & Data & plain & spec.\ mean [CI] & spec.\ median & speedup mean [CI] & speedup median & $<$1.5$\times$ & $\tau$ range\\
\midrule
8B & MT-Bench & 343.1 & 805 [722, 893] & 703 & 2.36 [2.11, 2.63] & 2.03 & 25/80 & 1.9--11.0\\
8B & HumanEval & 337.2 & 1481 [1423, 1544] & 1442 & 4.40 [4.22, 4.61] & 4.26 & 0/80 & 5.0--13.2\\
8B & GSM8K & 342.1 & 977 [948, 1007] & 971 & 2.86 [2.77, 2.94] & 2.83 & 0/80 & 3.5--8.1\\
27B & MT-Bench & 110.9 & 312 [295, 331] & 290 & 2.82 [2.66, 2.99] & 2.61 & 0/80 & 2.3--6.4\\
27B & HumanEval & 110.4 & 349 [338, 361] & 346 & 3.17 [3.06, 3.28] & 3.13 & 0/80 & 3.0--5.8\\
27B & GSM8K & 110.9 & 383 [368, 397] & 382 & 3.45 [3.32, 3.58] & 3.44 & 0/80 & 2.9--5.9\\
35B-A3B & MT-Bench & 331.8 & 718 [681, 756] & 694 & 2.16 [2.05, 2.27] & 2.09 & 4/80 & 2.9--6.9\\
35B-A3B & HumanEval & 332.2 & 814 [792, 837] & 814 & 2.45 [2.38, 2.52] & 2.45 & 0/80 & 3.7--7.0\\
35B-A3B & GSM8K & 331.2 & 869 [848, 890] & 879 & 2.62 [2.56, 2.68] & 2.65 & 0/80 & 4.0--6.8\\
\bottomrule
\end{tabular}
\caption{H100 per-prompt decoding statistics (tokens/s), with 95\% prompt-level bootstrap intervals in brackets.}
\label{tab:stats}
\end{table*}

\section{Timing Sensitivity and Multi-Seed Parity Audit}
\label{app:audit}

\subsection{Workload Decode-Time Ratio and Early-Stop Sensitivity}
Whereas Table~\ref{tab:stats} weights each prompt equally, dividing total plain decode time by total speculative decode time across all 240 generations (255 timed tokens each, excluding prefill) yields workload wall-clock speedups of $1.95$--$4.26\times$ (Table~\ref{tab:audit}, \emph{Time}). Across the 720 speculative \llama{} server requests, 147 stopped before 256 tokens; Table~\ref{tab:main} retains all 80 prompts per task (\emph{All}), while the sensitivity column (\emph{Subset}) restricts both engines to the $n$ prompt indices where \texttt{llama-server} emitted all 256 tokens. On this matched-length subset, \sys{} sustains a $1.44$--$1.80\times$ lead across all nine cells ($1.63\times$ vs.\ $1.88\times$ on 8B chat; $1.44\times$ vs.\ $1.29\times$ on 27B math).

\begin{table}[htbp]
\centering\footnotesize
\setlength{\tabcolsep}{3pt}
\begin{tabular}{@{}llrrrr@{}}
\toprule
Model & Task & Time & $n$ & All & Subset \\
\midrule
8B & MT-Bench & 1.95 & 49 & 1.88 & 1.63 \\
 & HumanEval & 4.26 & 55 & 1.85 & 1.80 \\
 & GSM8K & 2.80 & 55 & 1.53 & 1.54 \\
\midrule
27B & MT-Bench & 2.65 & 60 & 1.36 & 1.46 \\
 & HumanEval & 3.10 & 64 & 1.40 & 1.46 \\
 & GSM8K & 3.35 & 50 & 1.29 & 1.44 \\
\midrule
35B-A3B & MT-Bench & 2.05 & 80 & 1.65 & 1.65 \\
 & HumanEval & 2.41 & 80 & 1.67 & 1.67 \\
 & GSM8K & 2.59 & 80 & 1.72 & 1.72 \\
\bottomrule
\end{tabular}
\caption{H100 timing audit. \emph{Time}: total plain divided by total speculative decode time within \sys{}. \emph{All} and \emph{Subset}: mean speculative throughput ratio over \llama{}+\texttt{DFlash(2)} on all 80 prompts and on the $n$ full-256-token server prompts.}
\label{tab:audit}
\end{table}

\subsection{Multi-Seed Sampling Protocol and Offline Verification}
For stochastic parity on H100 (\texttt{v0.1.1} CUDA~13 binary), we evaluate the first 10 prompts per task across all three models under nucleus sampling ($T{=}0.7$, $\text{top-}p{=}0.95$, 64-candidate prefilter) across four seeds ($\{3,5,7,11\}$, 360 pairs in total), verifying exact agreement across all 256 generated token IDs in every run. Running \texttt{python3 audit\_h100.py} (alongside \path{seed_check.py} in \path{baseline-provenance/}) verifies all 2,160 greedy and 360 sampled H100 token sequences, checks their SHA-256 digests, and reproduces Tables~\ref{tab:main} and~\ref{tab:audit} without a GPU.

\section{Cross-GPU Detailed Benchmarks}
\label{app:hardware}
Tables~\ref{tab:a100} and~\ref{tab:rtx} report the full nine-cell throughput matrices on NVIDIA A100-80GB (\texttt{sm\_80}, CUDA~12.4) and NVIDIA RTX PRO 6000 Blackwell (\texttt{sm\_120}, CUDA~13.0) summarized in Table~\ref{tab:portability}. Plain and speculative outputs match token for token across all 720 pairs on A100 and all 2,160 pairs on RTX PRO 6000.

\begin{table*}[tbp]
\centering\scriptsize
\setlength{\tabcolsep}{4pt}
\begin{tabular}{llrrrrrrr}
\toprule
Model & Data & ll. plain & ll.+DFlash(2) & \sys{} plain & \sys{} spec. & plain/ll. & spec./ll.+DF & tok./cyc.\\
\midrule
8B & MT-Bench & 139.8 & 232.3 & 192.5 & 473.5 & 1.38 & 2.04 & 4.2\\
8B & HumanEval & 139.9 & 439.0 & 191.3 & 872.4 & 1.37 & 1.99 & 7.8\\
8B & GSM8K & 139.4 & 353.2 & 192.3 & 577.1 & 1.38 & 1.63 & 5.1\\
27B & MT-Bench & 55.0 & 142.6 & 67.5 & 187.3 & 1.23 & 1.31 & 3.7\\
27B & HumanEval & 55.3 & 154.2 & 67.1 & 205.9 & 1.21 & 1.34 & 4.1\\
27B & GSM8K & 55.6 & 180.9 & 67.5 & 227.4 & 1.21 & 1.26 & 4.5\\
35B-A3B & MT-Bench & 151.7 & 247.7 & 207.2 & 448.4 & 1.37 & 1.81 & 4.6\\
35B-A3B & HumanEval & 152.2 & 281.0 & 206.7 & 513.8 & 1.36 & 1.83 & 5.3\\
35B-A3B & GSM8K & 150.3 & 294.1 & 207.0 & 546.9 & 1.38 & 1.86 & 5.6\\
\bottomrule
\end{tabular}
\caption{Decoding throughput (tokens/s) on NVIDIA A100-80GB (\texttt{sm\_80}, CUDA~12.4; 80 prompts per row, one run each on a dedicated GPU) against plain and native \texttt{DFlash(2)} \llama{}. All 720 plain/speculative pairs match identically.}
\label{tab:a100}
\end{table*}

\begin{table*}[tbp]
\centering\scriptsize
\setlength{\tabcolsep}{4pt}
\begin{tabular}{llrrrrrrrr}
\toprule
Model & Data & ll. plain & ll.+DFlash(2) & \sys{} plain & \sys{} spec. & plain/ll. & spec./ll. & spec./ll.+DF & tok./cyc.\\
\midrule
8B & MT-Bench & 229.0 $\pm$ 5.9 & 414.9 & 254.8 $\pm$ 2.0 & 652 $\pm$ 351 & 1.11 & 2.8 & 1.57 & 4.2\\
8B & HumanEval & 229.8 $\pm$ 3.9 & 805.5 & 253.1 $\pm$ 1.7 & 1250 $\pm$ 259 & 1.10 & 5.4 & 1.55 & 7.8\\
8B & GSM8K & 230.2 $\pm$ 3.2 & 635.5 & 254.5 $\pm$ 0.9 & 794 $\pm$ 128 & 1.11 & 3.4 & 1.25 & 5.1\\
27B & MT-Bench & 77.6 $\pm$ 0.7 & 209.6 & 80.2 $\pm$ 0.1 & 220 $\pm$ 57 & 1.03 & 2.8 & 1.05 & 3.7\\
27B & HumanEval & 77.7 $\pm$ 0.2 & 231.9 & 80.2 $\pm$ 0.0 & 249 $\pm$ 39 & 1.03 & 3.2 & 1.07 & 4.2\\
27B & GSM8K & 77.7 $\pm$ 0.1 & 273.3 & 80.2 $\pm$ 0.0 & 273 $\pm$ 45 & 1.03 & 3.5 & 1.00 & 4.6\\
35B-A3B & MT-Bench & 263.4 $\pm$ 7.4 & 494.2 & 271.1 $\pm$ 2.6 & 655 $\pm$ 158 & 1.03 & 2.5 & 1.33 & 4.6\\
35B-A3B & HumanEval & 266.3 $\pm$ 2.9 & 563.2 & 272.5 $\pm$ 0.8 & 751 $\pm$ 95 & 1.02 & 2.8 & 1.33 & 5.2\\
35B-A3B & GSM8K & 266.1 $\pm$ 2.9 & 596.2 & 272.4 $\pm$ 0.9 & 799 $\pm$ 94 & 1.02 & 3.0 & 1.34 & 5.6\\
\bottomrule
\end{tabular}
\caption{Decoding throughput (tokens/s) on NVIDIA RTX PRO 6000 Blackwell (\texttt{sm\_120}, CUDA~13.0; 240 runs per row for plain/\sys{}, 80 prompts $\times$ 1 run for \llama{}+\texttt{DFlash(2)}). All 2,160 plain/speculative pairs match identically.}
\label{tab:rtx}
\end{table*}

\section{Ablation, Prefill, and Batched Decoding}
\label{app:additional}
Tables~\ref{tab:abl}--\ref{tab:batch} provide the detailed H100 operating points analyzed in Section~\ref{sec:analysis}. Table~\ref{tab:abl} isolates suffix lookup, neural \texttt{DFlash(2)} drafting, and their cascade on the first 20 prompts of \texttt{MT-Bench} and \texttt{HumanEval}. Table~\ref{tab:prefill} reports single-sequence input prefill throughput from 945 to 10,999 tokens; for prompts of at least 128 tokens, both modes execute chunked FP16/INT8 projections and a 64-row WY solver on GDN layers. Table~\ref{tab:batch} compares aggregate plain-batch decoding throughput ($B \in \{1,4,8,16\}$) against \texttt{llama-batched-bench}, preserving exact single-sequence parity under fixed KV layouts (contiguous FP16, 32-token \texttt{-{}-kv-paged}, or INT8 \texttt{-{}-kv q8}); concurrent speculative serving and vision inputs are enabled via \texttt{-{}-lanes} and \texttt{-{}-mmproj}.

\begin{table}[tbp]
\centering\footnotesize
\setlength{\tabcolsep}{3.5pt}
\begin{tabular}{llrrrr}
\toprule
Model & Data & plain & lookup & draft & both\\
\midrule
8B & MT-Bench & 330.6 & 395.1 & 507.5 & 519.5\\
8B & HumanEval & 325.5 & 557.1 & 1301.5 & 1396.7\\
27B & MT-Bench & 110.8 & 117.5 & 273.2 & 276.6\\
27B & HumanEval & 110.3 & 118.2 & 335.5 & 345.1\\
\bottomrule
\end{tabular}
\caption{Proposal-stage ablation on H100 (tokens/s; first 20 prompts, one run each): suffix lookup only, neural block draft only, and both combined.}
\label{tab:abl}
\end{table}

\begin{table}[tbp]
\centering\footnotesize
\setlength{\tabcolsep}{4pt}
\begin{tabular}{llrrrr}
\toprule
 & & \multicolumn{4}{c}{prompt tokens}\\
\cmidrule(lr){3-6}
Model & engine & 945 & 2,699 & 5,999 & 10,999\\
\midrule
8B & \sys{} & 26.3 & 23.9 & 21.1 & 17.7\\
 & llama.cpp & 9.9 & 9.9 & 9.6 & 9.0\\
27B & \sys{} & 6.66 & 6.60 & 6.56 & 6.20\\
 & llama.cpp & 2.04 & 2.46 & 2.65 & 2.68\\
35B-A3B & \sys{} & 18.2 & 26.2 & 25.9 & 25.5\\
 & llama.cpp & 5.06 & 6.90 & 7.71 & 7.89\\
\bottomrule
\end{tabular}
\caption{H100 single-prompt prefill throughput (thousand input tokens/s, best of three runs on identical token sequences).}
\label{tab:prefill}
\end{table}

\begin{table}[tbp]
\centering\footnotesize
\setlength{\tabcolsep}{3pt}
\begin{tabular}{rrrrrr}
\toprule
 & \multicolumn{2}{c}{27B} & \multicolumn{2}{c}{35B-A3B} & \\
\cmidrule(lr){2-3}\cmidrule(lr){4-5}
$B$ & \sys{} & llama & \sys{} & llama & Ratio\\
\midrule
1 & 109.5 & 90.5 & 329 & 260 & 1.21/1.27\\
4 & 414.6 & 314 & 900 & 820 & 1.32/1.10\\
8 & 804 & 616 & 1319 & 1133 & 1.31/1.16\\
16 & 1097 & 936 & 1671 & 1594 & 1.17/1.05\\
\bottomrule
\end{tabular}
\caption{Aggregate plain-batch decoding throughput (tokens/s) on H100 versus \texttt{llama-batched-bench}; \emph{Ratio} reports \sys{}/\llama{} for 27B and 35B-A3B, respectively, with each sequence matching its single-stream output.}
\label{tab:batch}
\end{table}

\end{document}